# Temporal stability limits of AI-based pathology: A longitudinal stress test of Gleason grading models

Xiaoyi Ji[1]†, Anders Blilie[2,3]†, Nita Mulliqi[1], Richard Salmon[4], Louise Collins[4], Einar Gudlaugsson[2], Andrea Camilloni[1], Martin Eklund[1], Emilius A.M. Janssen[2,5,6], Kimmo Kartasalo[7,8,1,9]

1. Department of Medical Epidemiology and Biostatistics, Karolinska Institutet, Stockholm, Sweden
2. Department of Pathology, Stavanger University Hospital, Stavanger, Norway
3. Faculty of Health Sciences, University of Stavanger, Stavanger, Norway
4. PathQA Ltd, United Kingdom
5. Department of Chemistry, Bioscience and Environmental Engineering, University of Stavanger, Stavanger, Norway
6. Institute for Biomedicine and Glycomics, Griffith University, Queensland, Australia
7. ELLIS Institute Finland, Espoo, Finland
8. Department of Computing, Faculty of Technology, University of Turku, Turku, Finland
9. Science for Life Laboratory (SciLifeLab), Karolinska Institutet, Stockholm, Sweden

† These authors contributed equally.

Correspondence to: Kimmo Kartasalo, kimmo.kartasalo@ki.se

# Abstract

While batch effects in different dimensions in digital pathology AI have been studied, temporal robustness, which is the ability of models to maintain stable performance as data characteristics change over time, remains largely unexplored. We investigated this issue through a controlled longitudinal stress test: a fixed set of 119 prostate core needle biopsy slides was repeatedly scanned on a Hamamatsu NanoZoomer S60 scanner every 14 days for one year, alongside a color calibration slide to assess color quality assurance across histopathology stains. We evaluated foundation model (FM) encoders and diagnostic models trained on ~60,000 WSIs either end-to-end or relying on FMs. FMs encoded strong temporal signatures in their representations; task-specific training partially reduced this encoding, while end-to-end training nearly eliminated it. The degree of temporal encoding varied across encoders and corresponded only partially to downstream performance stability, demonstrating that prediction-level monitoring alone may not detect underlying representational vulnerabilities. Neither including target-domain data nor adding training data beyond a minimal threshold reliably mitigated temporal sensitivity. Scanner color reproducibility fluctuated over the study period, with a distinct shift after a scanner maintenance event, indicating a potential source of non-biological, time-related signatures. This study reveals that FM encoders inherently preserve time-related signatures, highlighting the need for representation-level quality assurance to ensure robust AI-assisted diagnostics over time.

# Introduction

Artificial intelligence (AI) has demonstrated considerable success in digital histopathology, with applications spanning cancer detection and grading[1–3], prediction of molecular biomarkers[4,5], and prognostication of patient outcomes[6,7]. Weakly supervised models developed for particular diagnostic applications have achieved clinical-grade performance, including in prostate cancer grading where automated systems have shown concordance with expert pathologists[8,9]. In parallel, self-supervised foundation models pretrained on large-scale whole-slide image datasets have emerged as general-purpose feature extractors[10–14]. These models offer flexibility for broader applications, achieving strong performance across diverse tissue types and clinical tasks with minimal task-specific adaptation[15]. Collectively, such advances indicate that AI is approaching viability for integration into clinical computational pathology workflows[16,17].

Clinical deployment, however, necessitates not only accurate diagnostic performance but also robust generalization across heterogeneous settings. A well-characterized obstacle is the presence of site-specific batch effects: systematic variation introduced by differences in tissue processing, staining protocols, and scanner characteristics across institutions. Such variation can be exploited by deep learning models, resulting in biased predictions and diminished generalizability to external cohorts[18,19]. Recent investigations have demonstrated that even foundation models, despite being trained on large and diverse datasets, are not immune to such variation. Kömen et al. showed that institution-specific signatures are retained within foundation model representations and can function as predictive shortcuts that override morphological information[20,21]. Thiringer et al. isolated scanner effects from biological confounders by digitizing the same tissue slides on multiple devices, demonstrating that foundation model embedding distances between scanners can exceed those between biological classes[22]. Together, these findings establish that non-biological variation encoded by deep learning models can be a potential threat to diagnostic reliability.

Whereas batch effects across institutions have been studied, comparatively little attention has been directed toward temporal robustness, the capacity of models to maintain consistently reproducible performance over time within a given deployment setting. The phenomenon of temporal degradation in machine learning models, sometimes termed "AI aging" or model drift and often driven by data drift, i.e., changes in the input data distribution over time, has been characterized across multiple domains including healthcare[23], prompting calls for continuous monitoring and systematic updating of deployed clinical algorithms[24,25]. A recent survey on performance degradation in deployed medical AI systems identified temporal data drift as a critical yet under-addressed threat to safe long-term clinical deployment[26]. However, existing investigations of temporal performance decline typically examine settings in which multiple factors change concurrently: patient populations evolve, diagnostic criteria undergo revision, and imaging equipment is replaced or upgraded[25,27]. Such confounded study designs preclude identification of the specific sources of variation responsible for performance degradation and, consequently, the interventions most likely to mitigate it.

Based on the studies above, the present study addresses a more circumscribed question: given that subtle technical variation over time is unavoidable in any clinical setting, are contemporary AI models sufficiently robust to accommodate it? Even within a single institution employing consistent diagnostic criteria and imaging equipment, temporal variation remains inevitable. Histological specimens may undergo gradual physicochemical changes, including chromatic fading of haematoxylin and eosin stains and oxidative tissue degradation[28], while digital histopathological scanners may exhibit drift attributable to optical calibration shifts, illumination source aging, or routine maintenance procedures[29,30]. Models trained on datasets comprising millions of images exhibiting substantial morphological and technical heterogeneity should, in principle, be invariant to such minor perturbations. Whether this assumption holds in practice, however, has not been systematically evaluated. To frame this investigation, we introduce the term temporal batch effects to denote systematic variation in digitized histopathology images arising from time-related changes in specimen or scanner characteristics.

To isolate temporal batch effects from confounding sources of variation, a controlled longitudinal stress test was designed, where a fixed cohort of prostate cancer biopsy specimens was digitized repeatedly using the same scanner periodically for one year together with a color calibration slide to monitor the scanner's color reproducibility. This repeated-measures design permitted evaluation of the stability of AI-assisted cancer diagnostic models while holding constant the factors that typically confound temporal analyses. Intuitively, the same specimens, digitized on the same scanner in the same laboratory and analyzed by the same AI model, should yield the same diagnosis each time; the resulting dataset, which we term PACMAN (**P**rostate **A**cquisition **C**ohort for **M**onitoring **A**lgorithm **N**on-stationarity), enables direct assessment of whether this expectation holds under conditions specifically engineered to minimize extraneous sources of variation. Beyond whether performance drifts occur, this study examines which factors may contribute to such instability, supported by independent color measurements of the digitization process, and how it might be mitigated, with potential implications for the design of quality assurance protocols.

# Results

**Figure 1** provides an overview of the study design, including the repeated scanning of 119 prostate biopsy slides with balanced International Society of Urological Pathology (ISUP) grade distribution and one physical Sierra color calibration slide (PathQA Ltd., UK) over 26 timepoints spanning one year, followed by inference using four AI models: an end-to-end task-specific attention-based multiple instance learning (ABMIL) model and three foundation model-based variants (UNI+ABMIL, Virchow2+ABMIL, and CONCH+ABMIL). The color variation of the scanner over time, quantified as the human-perceptible CIEDE2000 color difference between each timepoint's digitized calibration slide and a spectrophotometer-derived reference, is shown in **Figure 2a**. The scanner's color profile for all hematoxylin and eosin (H&E) hues generally exhibited subtle fluctuations, with a more pronounced shift in the color reproducibility between weeks 22 and 24, matching a scanner maintenance event documented in the laboratory technician's logbook. Deeper investigation of the relationship between several similar-but-different hues relevant to the prostate biopsy staining before and after the scanner maintenance event (**Figure 2b**) revealed different drifts in different colors over the first 22 weeks, which then reorder in their perceptible color differences after the maintenance event. The scanner presents a technical color ‘fingerprint’ that changes with time and use, potentially affecting consistent image presentation to AI.

## Temporal consistency in model performance

The question of whether temporal variation affected diagnostic outputs was first assessed at the prediction level. For each of the four task-specific models which were previously trained on the same set of data consisting of over 60,000 WSIs from multiple clinical cohorts[9], ISUP grade predictions were generated for the 119 slides at each of the 26 timepoints. The end-to-end model employed an EfficientNet-V2-S encoder jointly trained with an ABMIL aggregation and classification module. The three foundation model-based variants (UNI+ABMIL, Virchow2+ABMIL, and CONCH+ABMIL) replaced the encoder with the frozen pretrained foundation model while keeping the trainable downstream ABMIL components unchanged. For all pairs of timepoints, linearly weighted Cohen's kappa (LWK) was computed between model predictions on the 119 slides, and the mean LWK at each time interval between scans was regressed on the interval length using weighted linear regression, such that a negative slope indicates declining diagnostic agreement on rescans of the same sample with increasing temporal separation (bootstrap 95% confidence intervals (CIs); see Methods).

To establish a reference for inherent AI pipeline variability, baseline kappas were derived from back-to-back scans acquired at study initiation, which demonstrated high but not perfect agreement for all four models (end-to-end: $\kappa = 0.940$, 95% CI [0.898, 0.972]; UNI+ABMIL: $\kappa = 0.969$ [0.939, 0.991]; Virchow2+ABMIL: $\kappa = 0.966$ [0.935, 0.988]; CONCH+ABMIL: $\kappa = 0.979$ [0.956, 0.996]), indicating that the pipeline exhibits inherent variability even under minimal temporal separation (**Figure 3**).

The end-to-end model exhibited a near-zero slope ($a = 0.003$/year, 95% CI [−0.005, 0.011]), indicating no statistically significant decline in prediction consistency within the one-year observation window, and all pairwise agreement values remained within the baseline confidence interval throughout the observation period. CONCH+ABMIL showed a similar pattern ($a = -0.001$/year, [−0.010, 0.007]), with no statistically significant degradation detected. In contrast, both UNI+ABMIL and Virchow2+ABMIL showed significantly negative slopes (UNI+ABMIL: $a = -0.027$/year, [−0.052, −0.010]; Virchow2+ABMIL: $a = -0.029$/year, [−0.056, −0.009]), indicating that prediction agreement decreased as the time between scans increased. For both models, pairwise agreement fell below the baseline confidence interval within approximately one year of temporal separation. These results demonstrated that temporal variation in data characteristics, even on a single scanner operated under consistent conditions, is sufficient to measurably affect the prediction consistency of some AI models for computational pathology. The extent of this degradation, however, differed across models that share identical aggregation and classification components but differ in their tile encoders, suggesting that the mechanisms underlying temporal instability warrant further investigation.

To place AI model variability into the context of human variability, we conducted an additional intra-observer variability analysis. The study pathologist A.B. independently graded the 119 slides twice: first using WSIs scanned at timepoint 1 and then, 7 months later, using WSIs scanned at timepoint 15. This design aligned the temporal separation between these two scanning sessions and the washout period applied to avoid the pathologist memorising the cases at 7 months. This experiment resulted in an intra-observer linear weighted kappa of 0.806 for ISUP score.

## Assessment of potential sources of variation

### Image sharpness

To investigate the most likely sources of variation, we first assessed whether variation in image sharpness could provide a straightforward explanation to the prediction instability. For each WSI at each timepoint, tile-level sharpness was quantified using Laplacian variance[31] and summarized per slide as the 10th percentile (p10) of the per-tile distribution. A low-percentile summary was chosen because out-of-focus regions are often localized[32] and attention-based models may base slide-level predictions on a small number of tiles, so poorly focused regions could alter predictions even when overall slide sharpness appears acceptable.

The distribution of p10 focus scores overlapped substantially between scans whose ISUP prediction matched the slide's majority prediction across timepoints and those whose prediction differed (**Figure 2c**). To examine whether changes in focus quality corresponded to changes in predictions, we compared all pairs of timepoints for each slide and calculated the correlation between the absolute difference in p10 focus scores and the absolute difference in ISUP predictions. This pairwise analysis revealed minimal correlation across all four models, with focus variation explaining less than 0.4% of variance in prediction instability (End-to-end: $r = -0.002$, $p = 0.65$; UNI+ABMIL: $r = 0.020$, $p < 0.001$; Virchow2+ABMIL: $r = 0.060$, $p < 0.001$; CONCH+ABMIL: $r = 0.060$, $p < 0.001$). These results indicated that image sharpness does not meaningfully contribute to the observed temporal prediction instability. Similar patterns were observed using median focus scores, which measured the general sharpness of the slide (**Extended Figure 1**).

### Tissue stain color degradation

Next, to examine whether it is possible to rule out tissue stain degradation affecting the aging slides as a primary driver of the observed temporal instability, spectrophotometric color measurements of a set of tissue slides (n=10) were compared against the scanner's color variation throughout the study period (see Methods). A degree of stain degradation was observed spectrophotometrically, but this change remained gradual and below the human-perceptible threshold of CIEDE2000 2.0 (at CIEDE2000 1.79) over the one-year observation period. In contrast, scanner-related color variation measured with the calibrant slide was substantially larger in magnitude and rate whilst being non-monotonic in character, with erratic fluctuations between consecutive timepoints, particularly following the maintenance event that occurred between Weeks 22-24 (**Extended Figure 2a**). Furthermore, a stress test in which multiple tissue slides were subjected to 100 consecutive high dosage scans produced no perceptible color change, confirming that the repeated scanning protocol using brightfield light in this study did not introduce measurable tissue degradation (CIEDE2000 = 0.08). These results indicate that degradation of the histological staining of the aging specimens does not dominantly account for the observed temporal instability in model performance.

### Scanner hardware color degradation

The RGB response of scanner hardware and brightfield light path broadly reveals three phases of distinct optical characteristics within even only the first 7 months (**Extended Figure 2b)**. An initial relative gradual drift in stability of the R, G, and B color responses was seen between Weeks 0-20, after which a significant change was seen following the service visit during Week 22-24. A stochastic, unstable phase then emerges with R, G and B responses relatively diverged with an overall gradual drift trend by the endpoint. These phases directly map to the human-perceptible CIEDE2000 impacts.

## Temporal signatures in tile-level representations

Having established that diagnostic reproducibility degraded significantly over time for two of the four evaluated models, we next investigated how temporal signatures are encoded in the models’ tile-level representations. Linear probing, a standard approach for evaluating learned representations, was employed to assess whether tile features contain information predictive of image acquisition time. The linear classifiers were trained on tile-level representations to predict either (i) binary pre-/post-maintenance labels or (ii) exact digitization timepoint among the 26 scanning sessions. Tiles were sampled from each timepoint (5,000 per timepoint for binary; 20,000 per timepoint for 26-timepoint classification) with data partitioned at the slide level to prevent information leakage between splits (see Methods).

### Foundation model encoder embeddings

Tile-level feature vectors extracted by three frozen foundation model encoders ($z_{FM}$) were evaluated first. Linear probes predicting whether the tile was acquired before or after scanner maintenance achieved high binary classification accuracy across all three encoders (UNI: 99.7%, Virchow2: 99.5%, CONCH: 88.8%), substantially exceeding the 50% chance level and illustrating strong encoding of maintenance-associated variation (**Table 1**). UNI and Virchow2 achieved near-perfect accuracy, while CONCH showed lower but still considerable temporal signature preservation.

For 26-timepoint classification, exact accuracy ranged from 10.4% (CONCH) to 20.3% (UNI), considerably higher than the 3.8% chance level (**Table 1**). These results demonstrated that besides the scanner maintenance associated shift, foundation model representations also captured finer-grained temporal variation between scanning sessions. Classification accuracy improved with tolerance windows of ±2 weeks (1 timepoint) and ±4 weeks (2 timepoints): for UNI, accuracy increased from 20.3% to 41.8% (±2 weeks) and 56.7% (±4 weeks), with similar patterns observed across the other encoders. The progressive improvement with wider tolerance windows suggested that the encoded temporal signatures reflect continuous drift within data, with predictions clustering near the correct timepoint.

## Task-specific model tile embeddings

Next, we assessed the effect of task-specific training on temporal encoding by comparing linear probing results on $z_{FM}$ with those on embeddings from the four task-specific models. Specifically, each task-specific model produces a tile-level embedding ($h_{E2E}$ for the end-to-end model, $h_{FM}$ for the foundation model-based variants) that serves as input to the attention aggregator for slide-level classification. Compared to $z_{FM}$, these embeddings have passed through a trainable projection layer optimized during Gleason grading training, during which tiles were also subjected to geometric and chromatic augmentation.

Task-specific training reduced temporal encoding in the foundation model-based systems to varying degrees (**Table 1**). For UNI, binary classification accuracy for pre-/post-maintenance detection decreased from 99.7% ($z_{FM}$) to 91.3% ($h_{FM}$), with 26-timepoint accuracy dropping from 20.3% to 10.8%. Virchow2 showed a similar pattern: binary accuracy declined from 99.5% to 86.1% and 26-timepoint accuracy from 18.8% to 9.2%. CONCH+ABMIL showed a reduction from 88.8% to 77.1% for binary and from 10.4% to 7.5% for 26-timepoint classification. These results indicated that weakly supervised training on a diagnostic task partially suppressed temporal information, though considerable encoding persisted across all three foundation model-based pipelines despite the applied augmentation and trainable projection.

In contrast, linear probes trained on $h_{E2E}$ achieved only 59.8% binary classification accuracy, and 4.9% for 26-timepoint classification, marginally above the 3.8% random guessing baseline, demonstrating that end-to-end training, which jointly optimized tile encoding, attention aggregation, and classification from diagnostic labels, produced representations largely devoid of time-related signatures.

## Feature space analysis

To further characterize how temporal information is organized within foundation model representations, we examined the geometric properties of the frozen encoder feature spaces ($z_{FM}$) by investigating where within the feature space temporal information resides, and how temporal variation manifests as geometric change over time.

Principal component analysis (PCA) was combined with linear probing to answer the first question. For each encoder, tile-level features were projected onto progressively larger subsets of principal components, and binary classification accuracy was evaluated on each projected subset (**Figure 4a**). UNI exhibited the most concentrated temporal encoding, with linear probes approaching full-feature performance using only approximately the first 30–40 of its 1,024 principal components, which accounted for over 50% of the total feature variance. Virchow2 showed a similar cumulative variance profile but required approximately 100 components to approach its full-feature baseline, indicating that its temporal information, while still residing within its dominant variance directions, is distributed across a broader set of them. CONCH showed a contrasting pattern, that although its cumulative explained variance accumulated much more rapidly, probing accuracy rose gradually and remained at a lower absolute level throughout, suggesting that most variability in CONCH's representations is captured by few directions, yet temporal information is not concentrated among them.

The geometric changes in feature space over time were quantified by two complementary metrics computed on slide-level embeddings, constructed by mean-pooling feature vectors across all tiles within each WSI under the assumption that temporal signatures are approximately uniformly distributed across tiles from the same scan. For each pair of timepoints, the average pairwise cosine distance ($D_{cos}$) was computed across all 119 slides to quantify the absolute magnitude of embedding drift, and the Mantel correlation ($r_{Mantel}$) was computed between inter-slide distance matrices to assess whether the global relational structure among slides was preserved (see Methods). Values were averaged across all timepoint pairs sharing the same time interval.

The analysis results are shown in **Figure 4b** and **4c**. Across the full observation period, UNI exhibited the largest absolute drift in $D_{cos}$ yet preserved global structure best as measured by $r_{Mantel}$, while CONCH showed the smallest displacement yet preserved structure less well. When the analysis was restricted to timepoints acquired after the maintenance event, $D_{cos}$ for UNI dropped substantially, confirming that a major portion of its total drift was attributable to the maintenance event. For all three encoders, $r_{Mantel}$ was observed to have steeper degradation as a function of time interval compared to the full time span analysis, particularly beyond approximately 150 days of time separation, although fewer timepoint pairs contribute at these intervals. This suggests that, although the maintenance event produced the largest absolute displacement, the gradual temporal variation during routine scanner operation may be more disruptive to the relational structure of the feature space than the discrete maintenance-driven shift. CONCH exhibited the steepest structural degradation among the three encoders in this restricted analysis, despite having the smallest absolute displacement throughout. $MR_{1NN}$, a metric assessing local slide identity preservation, showed consistent patterns (**Extended Figure 3**).

## The impact of training data on temporal sensitivity

Finally, we studied whether the composition and quantity of training data impacts the models’ sensitivity to temporal variation. The following analyses were performed for the end-to-end, UNI+ABMIL, Virchow2+ABMIL and CONCH+ABMIL models.

### Effect of target domain data

The main training set included Stavanger University Hospital data among multiple clinical cohorts[9], i.e., samples from the same institution as the time-series dataset of the current study. While the patients included in the current study were not involved in the training of the models, they represent an internal (in-domain) validation due to their shared origin with the training data. To evaluate whether temporal variability is associated with broader cross-site generalisation effects, we re-trained models using subsets of the main training cohort: i) Only WSIs from the STHLM3 trial[33] scanned with an Aperio AT2 scanner at Uppsala University, ii) A mixture of Uppsala and Stavanger scanned data, with matched ISUP distributions (see Methods).

Including Stavanger data in training substantially improved baseline and overall agreement for the end-to-end model, UNI+ABMIL and CONCH+ABMIL, with minimal change for Virchow2+ABMIL (**Figure 5**). However, this improvement in absolute performance was accompanied by increased degradation over time for the end-to-end and UNI+ABMIL models. For the end-to-end model, the regression slope shifted from non-significant ($a = -0.029$/year, $[-0.072, 0.044]$) to significantly negative ($a = -0.034$/year, $[-0.067, -0.011]$). UNI+ABMIL showed a similar pattern, shifting from non-significant ($a = -0.004$/year, $[-0.029, 0.018]$) to significantly negative ($a = -0.057$/year, $[-0.094, -0.028]$). In contrast, Virchow2+ABMIL exhibited significant stability degradation under both training conditions, with slopes that were not statistically distinguishable ($a = -0.028$/year, $[-0.057, -0.007]$ to $a = -0.022$/year, $[-0.040, -0.006]$); adding target domain data neither introduced nor mitigated stability degradation for this model. CONCH+ABMIL remained stable under both training conditions ($a = -0.002$/year, $[-0.032, 0.027]$ to $a = -0.004$/year, $[-0.016, 0.009]$), gaining higher overall agreement from target domain data with increased but not significant degradation. These findings suggested that including target domain data (i.e., data from the same clinical site where the model is to be deployed) in training may improve short-term stability while simultaneously increasing stability degradation over time. The effect varied across model architectures, indicating that the interaction between domain adaptation and temporal stability degradation may depend on model design.

## Effect of training data quantity

We next examined whether adding training data mitigates temporal encoding and stability degradation (**Figure 6**). Models were trained using 1% to 100% of the main training dataset, with random sampling stratified by grade distribution. For the end-to-end model, linear probing accuracy decreased substantially with larger training sets (binary: 0.770 at 1% to 0.598 at 100%), approaching random chance and indicating reduced temporal encoding in tile embeddings; this reduction plateaued around 20% of training data, with minimal further improvement at larger sizes. The effect was however limited for foundation model-based systems, consistent with temporal signatures originating primarily from the frozen encoder.

A minimum training data size was necessary for performance stability, with the end-to-end, UNI+ABMIL and Virchow2+ABMIL models showing marked improvement in stability degradation from 1% to 5% of training data, whereas CONCH+ABMIL remained close to zero across all training sizes. However, beyond this threshold, increased training data did not reliably reduce stability degradation. At 100% training data, UNI+ABMIL and Virchow2+ABMIL still exhibited slopes significantly different from zero, whereas at intermediate sizes (UNI+ABMIL at 30%, Virchow2+ABMIL at 20%) slopes approached zero. This non-linear relationship suggests that simply increasing the amount of the training data is not a reliable strategy for mitigating temporal stability degradation, particularly for foundation model-based systems, whose encoders are kept frozen.

# Discussion

This study presents, to our knowledge, the first controlled and quality-measured longitudinal experiment designed to isolate temporal batch effects in AI-assisted digital pathology. By repeatedly digitizing a fixed set of prostate biopsy slides on a single scanner over one year, the study design eliminated confounding factors that typically accompany temporal analyses, including changes in patient populations, diagnostic criteria, and differences between imaging equipment, thereby enabling direct assessment of whether contemporary AI models are robust to the subtle technical variation inherent to any clinical deployment setting. In contrast to existing work addressing cross-site batch effects or cross-scanner generalization, the variation examined here represents a considerably narrower axis: the gradual drift that occurs in routine clinical practice even when all humanly-controllable parameters are held constant. The findings demonstrate that such variation, despite its subtlety, is sufficient to measurably affect both the internal representations and diagnostic outputs of state-of-the-art pathology AI models. In clinical practice, where each patient's slide is encoded with the temporal characteristics at the moment of digitization, if the AI model's representation of morphologically similar tissue drifts over months, its judgments on clinically comparable cases may diverge in a manner undetectable through any single-timepoint validation. As a result, AI may exhibit ‘aging’ and degrade in performance even after a certification of clinical validity and safety.

Representation-level analysis revealed that foundation models strongly encode temporal signatures that task-specific training of projection layers and downstream classifiers can only partially suppress. We observed a gradient from near-perfect temporal decodability in frozen encoder features, through partial reduction in foundation model-based ABMIL embeddings, to near-chance levels in end-to-end embeddings. A possible interpretation is that end-to-end training allows the supervised gradient signal from the diagnostic loss to actively discourage features irrelevant to grading, whereas frozen encoders preserve subtle variations captured during self-supervised pretraining across multiple types of tissue biopsies. The foundation models evaluated were pretrained on large-scale histopathology data, ranging from $10^5$ to over $10^6$ WSIs or image-caption pairs (**Extended Table 1**)[10–12], with extensive color and geometric augmentation that is typically designed to cover broad, generic variation rather than informed by real-world measured variation. The persistence of strong temporal signatures despite this scale of exposure indicates that pretraining augmentation may not exhaust the space of non-biological variation encountered at deployment, consistent with the cross-site findings[21]. Importantly, the correspondence between representation-level temporal encoding and prediction-level instability was not absolute. CONCH+ABMIL maintained stable predictions within the one-year observation window, across all training data configurations, despite its encoder retaining substantial temporal signatures, demonstrating that performance consistency within a given period does not rule out latent sensitivity within the feature space. This carries practical implications: conventional performance monitoring based solely on population-level prediction metrics may fail to detect underlying vulnerabilities that manifest only under extreme conditions, such as via equipment servicing or component changes, or longer observation periods where scanner degradation may occur through usage intensity without routine or reliable recalibration.

The feature space geometry analysis offered a possible explanation for the differential behavior across encoders. The PCA results showed that in UNI and Virchow2, temporal information was aligned with the dominant variance directions of the feature space, whereas in CONCH it resided largely outside them, consistent with the higher linear decodability of temporal signatures from UNI and Virchow2 features. Such alignment is particularly relevant when foundation model features are used with little task-specific training, as in similarity-based retrieval or few-shot classification. Trainable downstream models such as ABMIL may learn to disregard these directions, but only to the extent that comparable variation is represented in the training data; otherwise, the temporal variation along dominant directions is more likely to propagate to predictions, consistent with the significant prediction degradation observed for UNI+ABMIL and Virchow2+ABMIL but not CONCH+ABMIL. The $D_{cos}$ and $r_{Mantel}$ analysis further revealed that large data drift does not necessarily entail structural disruption in feature space: UNI's substantial displacement was driven primarily by the discrete maintenance event while the inter-slide relationships were mostly preserved, whereas accumulated drift in data character, despite being smaller in magnitude, eroded relational structure more progressively. This was particularly the case for CONCH, whose compact feature space appears to afford less tolerance to relative perturbation. This distinction suggests that discrete events such as scanner maintenance may be less threatening to diagnostic consistency than the slower, non-uniform accumulation of temporal variation that is inherently harder to detect and monitor unless an external, standardised and independent measurement method is used.

The color analysis based on the Sierra calibrant slide provided additional context for these findings. The distinct feature space behavior seen between the full observation period and the post-maintenance analysis would be difficult to reconcile with tissue color degradation as the primary driver, since imperceptible monotonic stain fading would affect both analyses equally. Detailed measurements further revealed that the scanner maintenance event altered not only the magnitude of perceptible scanner color changes (Extended Figure 2a) caused by fundamental variation in the underlying optical system characteristics (Extended Figure 2b) but also the multidimensional structure of the scanner's color profile, including changes in the relative ordering of H&E-relevant hue accuracies (**Figure 2b**). This effectively presents a qualitatively distinct imaging context (a temporal “fingerprint”) to the encoders, which is also consistent with the near-perfect binary classification accuracy observed in linear probing.

Neither the inclusion of target domain data in training nor increasing training data volume fully reliably resolved the temporal stability problem. Incorporating target domain data may improve baseline agreement but simultaneously exacerbates stability degradation. For UNI+ABMIL, extrapolation of the fitted regression lines indicated that prediction concordance for the model trained with target domain data would fall below that of the model trained without target domain data after approximately 1.6 years. This is a pattern consistent with what has been termed temporal overfitting in the AI aging literature[23], where the model becomes anchored to a specific temporal “snapshot” of the target domain's imaging characteristics, gaining short-term accuracy at the cost of accelerated degradation as conditions drift from that snapshot. Increasing training data volume exhibited a threshold effect, such that a minimum of approximately 5% (~3,000 WSIs) of the full dataset was necessary for basic prediction stability in most models, yet beyond this threshold, additional data did not consistently mitigate stability degradation. For foundation model-based systems, the effect of data scaling was limited, consistent with temporal signatures originating primarily from the frozen encoder. Collectively, these findings suggest that simply adding more training data (whether in-domain or out-of-domain relative to the intended deployment site) is insufficient to address the fundamental issue of temporal signatures encoded within feature representations.

Despite the observed temporal instability, these findings should not be interpreted as undermining the applicability of AI-assisted diagnosis in clinical practice or as cause for immediate alarm. The intra-observer agreement of the study pathologist measured here ($\kappa = 0.806$ at 7 months) is consistent with published reports of intra-observer variability in prostate cancer Gleason grading, in which weighted kappa values of 0.79–0.84 have been documented for primary Gleason pattern assessment[34]. All four evaluated AI models maintained substantially higher pairwise agreement across comparable or greater temporal separations. Although the ultimate objective should be to achieve a fully deterministic AI system whose performance is immune to temporal variation, the temporal inconsistency observed in AI predictions over the 1-year observation period remains well within the range of pathologists' routine intra- and inter-observer variability, supporting the continued development and clinical integration of AI-assisted diagnostic systems.

Several directions for future investigation emerge from this work. The PACMAN dataset and stress-test framework introduced in this study could serve as a community benchmark for evaluating temporal robustness of future pathology AI systems, and the development of standardized temporal stability testing and reporting protocols would represent a practical step toward the quality assurance infrastructure that clinical-grade AI demands. Preprocessing-based approaches, such as physical color calibration of scanners conducted routinely[35], represent a potential strategy for weakening temporal variation at its source. The identification of potential scanner-specific temporal color ‘fingerprints’ may also offer an opportunity to devise QA metrics for triggering safety interventions. For example, the altered accuracy and order of the CIEDE2000 multi-hue fingerprint between Week 22-24 (**Figure 2b**) directly correlates with a dramatic drop in performance of the UNI and Virchow2 models (**Figure 3**).

While many sources of variation may be controllable with more stringent QA in the laboratory, targeted computational approaches for mitigating the effects of any residual variation are also worth exploring. The mechanisms by which foundation model encoders encode temporal signatures, despite large-scale and diverse pretraining, remain to be elucidated, including whether this sensitivity is attributable to specific aspects of the pretraining paradigm, architecture, or training data composition. One possibility is that subtle color and texture differences, while irrelevant to a specific diagnostic task, remain informative for general-purpose models, for example in distinguishing tissue types, and are therefore retained during pretraining. Foundation models pretrained on more circumscribed data distributions, such as a single organ or cancer type, may thus warrant investigation as an intermediate design that reduces the space of irrelevant variation. In the present study, task-specific adaptation comprised only a single trainable projection layer on top of a frozen encoder. Recent work has shown that fine-tuning foundation models, for example with contrastive objectives on matched multi-scanner and multi-stain images, can substantially improve robustness to scanner and staining variation while largely maintaining downstream performance[36,37], and similar strategies using repeated scans of the same tissue over time may likewise improve temporal robustness. Furthermore, the PCA analysis presented here suggests that temporal and biological signatures may occupy partially separable subspaces. Projection-based methods to selectively remove temporal components while preserving morphological information may enable temporally robust inference without necessitating full encoder retraining. Post-hoc robustification of foundation model representations has been shown to reduce, though not eliminate, the impact of site-specific signatures[21], suggesting that analogous approaches targeting temporal signatures warrant evaluation. A comprehensive benchmarking of such approaches for suppressing temporal variability in computational pathology should be conducted in future studies.

This study also has limitations. While the color analysis demonstrated that scanner-related variation was the dominant contributor to the temporal differences observed between timepoints, gradual tissue degradation represents an inherent component that cannot be experimentally prevented, and its precise contribution to the temporal signatures detected by foundation model encoders cannot be fully disentangled within the current design. Additionally, all digitization was performed within the same lab, and the generalizability of the observed effects across scanner platforms and operating protocols remains to be established. Moreover, the temporal variation observed here arose within a single scanner. However, differences between scanner models are known to be substantial[38] and to affect AI reliability[35], and foundation model features have been shown to encode scanner identity almost perfectly[39]. In clinical settings with multiple scanners, each potentially drifting differently over time, the combined effect of cross-scanner and temporal variation may therefore exceed that observed in the present study. The one-year observation period may not capture longer-term degradation patterns, and replication across multiple sites would strengthen the generalizability of the findings, though the logistical demands of coordinating year-long repeated scanning protocols precluded multi-center execution in the present study. Finally, the slide set of 119 specimens, while spanning a balanced ISUP grade distribution, constrains the morphological diversity represented.

In conclusion, this study demonstrates that temporal batch effects constitute a measurable and previously undercharacterized source of variation in AI-assisted digital pathology. When model encoders exhibit pronounced sensitivity to subtle temporal batch effects in their learned representations, this information can propagate through downstream components and affect the performance consistency. Critically, conventional population-level evaluation metrics may mask representational vulnerabilities. These findings carry implications that extend beyond the diagnostic application examined in this study. As computational pathology advances toward longitudinal patient modeling, exemplified by recent multimodal temporal foundation models that integrate data across a patient's entire care trajectory to support tasks such as disease progression prediction and treatment response estimation[40,41], the assumption that representations of histopathological images acquired at different timepoints occupy a consistent feature space becomes a prerequisite. If the encoder introduces systematic temporal confounders into these representations, any downstream model that compares or aggregates features across timepoints risks learning temporal artifacts rather than biological progression. These findings underscore the necessity of incorporating temporal stability monitoring, at both the equipment and model level, into quality assurance frameworks as an explicit criterion in clinical deployment, and of optimizing encoder architectures or calibration strategies that actively suppress non-biological temporal variation before it can contaminate longitudinal analyses.

# Methods

## Ethical considerations

This study included samples collected at Stavanger University Hospital, Norway, which were de-identified and transferred for analysis to Karolinska Institutet, Sweden, in an anonymized format. The sample collection and analysis were approved by the Regional Committee for Medical and Health Research Ethics (REC) in Western Norway (permits REC/Vest 80924, REK 2017/71) and the Swedish Ethical Review Authority (permit 2019-05220). The study complies with the Declaration of Helsinki. Patient involvement in this study was supported by the Swedish Prostate Cancer Society.

## Data collection

To study temporal variation under controlled conditions, we assembled the PACMAN dataset, a fixed set of 119 H&E-stained prostate core needle biopsy slides together with one physical color calibration slide (Sierra), which was included to capture the scanner’s color reproducibility performance at each digitization time point and to support downstream color analyses[35]. The set size corresponded to two full loads of the scanner's 60-slide capacity, allowing all slides to be digitized in two consecutive runs at each timepoint. The biopsy slides were selected from archival specimens in Stavanger University Hospital, which were collected as part of routine clinical processing between 2017-2018, spanning a balanced diagnostic spectrum from benign (ISUP 0) to ISUP grade 5, and based on minimal quality criteria (sufficient tissue, non-fragmented material, and acceptable staining). Between scanning sessions, slides were stored under standard laboratory conditions.

All digitization was performed at the Department of Pathology, Stavanger University Hospital, using a Hamamatsu NanoZoomer S60 whole-slide scanner at 40× magnification. To establish a baseline for AI pipeline performance variability, two consecutive scans were acquired at the start of the study by scanning the full batch back-to-back (i.e., the second run was initiated immediately after completion of the first). Subsequently, the same set of slides was re-scanned at 14-day intervals over one year (September 2023-August 2024), yielding 26 longitudinal time points, each comprising 119 tissue WSIs plus the Sierra calibration slide image.

To minimize avoidable varying factors and confounders, all scans were performed by the same two operators (A.B. and one laboratory technician) following a consistent scanning protocol. Scans used the equipment's built-in automated focus detection, with no focus areas or focus points assigned manually. Acceptance of the scanning results was guided by the software-reported focus score, with a predefined threshold of >80%, with re-scanning performed as needed to meet this criterion. In addition, a scanner diary maintained by the laboratory technician documented notable events (e.g., maintenance or other interventions) occurring during the study period; these events were considered for interpretation in following analyses.

## AI models

### WSI pre-processing

All WSIs underwent a standardized preprocessing pipeline to identify tissue regions and extract high-resolution patches for downstream inference[42]. First, a coarse tiling of the full WSI was generated by extracting 512×512 px patches at 8.0 μm/px across the entire slide with 25% overlap, and the resulting low-resolution patches were processed by an automated tissue detection model based on a UNet++ architecture[43] with a ResNet-18 encoder[44] pretrained using semi-weakly supervised learning[45]. Pixel-wise tissue segmentations were then stitched to produce a binary tissue mask for each WSI.

Next, high-resolution patches of 256×256 px were extracted at 1.0 μm/px from tissue-positive regions with 50% overlap (128 px stride). Patches were required to contain at least 10% tissue content to reduce background sampling, and were downsampled to 1.0 μm/px using Lanczos resampling from the nearest higher-resolution pyramid level. For computational efficiency, extracted patches (JPEG format) were organized at the WSI level, with one TFRecord[46] per WSI.

### End-to-end task-specific ABMIL model

The end to end model in this study was an attention-based multiple instance learning (ABMIL) system for Gleason pattern classification[47]. Each 256×256 patch was encoded by an ImageNet-pretrained EfficientNet-V2-S backbone[48] to produce 1,280-channel feature maps, which were converted to a 1,280-dimensional vector by adaptive average pooling. A fully connected layer mapped these patch representations to 1,000 dimensions. Patch embeddings were then passed through the ABMIL attention module, which first applied a further FC layer consisting of linear projection + ReLU activation[49] + Dropout to produce the tile-level representation $h_{E2E}$ (512 dimensions) used for downstream analyses, and subsequently computed gated attention scores over tiles to enable attention-weighted aggregation into a WSI-level representation for classification. The model outputs probability distributions for primary and secondary Gleason patterns across four classes (benign, Gleason pattern 3, 4, 5).

Model development followed 10-fold cross-validation using 61,483 WSIs from 4,467 patients across three clinical cohorts (Capio S:t Göran Hospital, Stavanger University Hospital, and Stockholm3[33]), resulting in an ensemble of 10 independently trained models. For inference, all WSIs were evaluated using a deterministic, single-pass test-time augmentation (TTA) scheme. In contrast to the published configuration that applies three TTAs per model, this streamlined strategy has been shown in internal testing to maintain predictive performance while substantially reducing computational cost. Specifically, each model was applied once using a fixed geometric transformation selected from a predefined set of eight operations (identity; horizontal/vertical flips; and 90°/270° rotations and their combinations), assigned deterministically by model index (model number modulo 8). Ensemble predictions were aggregated by majority voting across the 10 model outputs, and corresponding ISUP grades were derived according to standard guidelines. Detailed descriptions of the architecture, training and inference pipeline are available in the published data protocol[50] and the original model publication[47].

## Foundation model based task-specific ABMIL models

Three transfer-learning-based task-specific ABMIL models were constructed by replacing the end-to-end model’s EfficientNet patch encoder and the subsequent FC layer with a pretrained histopathology foundation model encoder, while keeping the downstream attention module, aggregation, and classification components unchanged. Specifically, we used UNI[10] (ViT-L/16, pretrained with DINOv2), Virchow2[11] (ViT-H/14, pretrained with DINOv2) and CONCH[12] (CoCa-trained ViT-B/16) as patch-level encoders. For all three models, the foundation encoder weights were kept frozen and served only to generate patch-level representations from the input tiles. The raw frozen encoder output was passed through the same trainable FC layer to produce a 512-dimensional tile-level embedding $h_{FM}$, which was then processed by the same gated attention module for attention-weighted aggregation and Gleason pattern prediction. Apart from substituting the encoder, model development and inference followed the same workflow as the end-to-end model.

## Foundation models for feature extraction

Publicly available histopathology foundation models were used as frozen feature extractors to obtain patch-level embeddings ($z_{FM}$) for representation-level analyses. Specifically, we used the same encoders employed in the task-specific models above: UNI, Virchow2, and CONCH. These models span vision-only and vision–language pretraining and were trained on 100K (UNI) and 3.1M (Virchow2) WSIs and on 1.17M image–caption pairs (CONCH), respectively, with additional tile-level sampling at large scale. For each model, image patches were resized to the model’s expected input resolution using the model-recommended preprocessing, and the final encoder output was used as the patch representation: the [CLS] token for UNI, the pooled image embedding for CONCH, and, following the developers' recommendation, the class token concatenated with the mean patch token for Virchow2 (2,560 dimensions). These embeddings also served as input to the task-specific models. A summary of the models’ configurations can be found in **Extended Table 1**.

## Linear probing of temporal signatures

To quantify temporal signatures in tile representations, we trained linear probing classifiers that map tile-level feature vectors to time-related labels. For each experiment, tiles were sampled from each time point and assigned labels either for (i) binary pre-/post-maintenance classification (time points 1–11 vs 12–26) or (ii) 26-class time point classification (predicting the exact acquisition time point). We used 5,000 tiles per time point for the binary task and 20,000 tiles per time point for the 26-class task. Data were split into train/validation/test partitions at the level of the physical biopsy slide, such that all repeated scans of the same slide across time points were confined to a single split to prevent morphological leakage between partitions. For the binary task, class imbalance arising from unequal numbers of time points before and after the maintenance threshold was addressed by downsampling the majority class within each split to match the minority class. Linear probes were implemented as single-layer linear classifiers trained with cross-entropy loss using Adam optimizer[51] (learning rate 0.001, batch size 128). The binary probes were trained for 20 epochs, selecting the checkpoint with the lowest validation loss, whereas the 26-class probes were trained for up to 50 epochs with early stopping (patience of 10 epochs). For all types of input representations, including frozen foundation-model tile embeddings and task-specific model tile embeddings, the described procedure was identical across experiments. For task-specific model embeddings, tile features were extracted from each of the 10 ensemble members and averaged across models to obtain a single ensemble feature vector per tile prior to probing.

## The impact of training data on temporal sensitivity

The controlled training datasets were constructed using subsets of the main training cohorts, with Uppsala University Hospital data (a subset of Stockholm3) and Stavanger data. The Uppsala-only dataset comprised 3,651 WSIs digitized with an Aperio AT2 scanner. For the mixed dataset, approximately 30% of Uppsala WSIs were substituted with Stavanger WSIs (2,657 Uppsala + 497 Stavanger WSIs), with substitution ratios accounting for differences in cores per slide (2 cores per Uppsala slide, 4 cores per Stavanger slide) to maintain comparable training information content. The ISUP grade distribution of the mixed dataset was matched to the Uppsala-only dataset to prevent diagnostic class distribution from confounding the comparison. Stavanger training data were digitized between February 2022 and February 2023, earlier than the time-series experiment scans of the current study (beginning September 2023). Model architecture and training procedures were otherwise identical to the main analysis.

# Statistical analysis

## Pairwise prediction agreement over time

For each model, LWK was computed between ISUP predictions on the 119 slides for all pairs of timepoints, yielding 325 pairwise agreement values (26 timepoints, 26×25/2 pairs). The baseline LWK was established between two back-to-back scans acquired at study initiation to measure the pipeline variability under minimal temporal separation.

Aggregated model agreement at each time interval was calculated as the mean LWK across all contributing timepoint pairs, and the relationship between model performance consistency and time interval was quantified using weighted least squares regression, with weights corresponding to the number of pairs contributing to each interval, which assigned greater influence to intervals with more observations.

Since standard regression confidence intervals may be unreliable as the kappa values were derived from overlapping timepoint pairs that are not statistically independent, we estimated 95% CI for regression slopes using bootstrap resampling over slides: for each of 1,000 iterations, slides were resampled with replacement, all pairwise kappas were recomputed and the slope was re-estimated. The 95% CI was derived from the 2.5th and 97.5th percentiles of the bootstrap distribution, and a slope was considered significantly different from zero if zero was not included in its 95% CI. Baseline kappa confidence intervals were similarly obtained by bootstrapping over slides.

## Feature space analysis

To characterize how temporal variation manifests as geometric change in the foundation model feature spaces, three complementary metrics were computed on slide-level embeddings derived from the frozen encoder features ($z_{FM}$). Slide-level embeddings were constructed by mean-pooling tile-level feature vectors across all tiles within each slide and used for analysis, as tiles cannot be spatially registered across scanning sessions, and diagnostic labels were only available at the slide level.

The average pairwise cosine distance ($D_{cos}$) was computed for each pair of timepoints by calculating the cosine distance between each slide's embedding at the two timepoints and averaging across all 119 slides. Cosine distance measures the angular displacement between two vectors, independent of their magnitudes, and ranges from 0 (identical direction) to 1 (orthogonal). The 1-nearest neighbor match rate ($MR_{1NN}$) was computed for each pair of timepoints by identifying, for each slide at one timepoint, its nearest neighbor by cosine distance at the other timepoint, and calculating the proportion of slides whose nearest neighbor was the same biopsy slide; an absolute temporally stable representation would yield $MR_{1NN} = 1.0$. The Mantel correlation ($r_{Mantel}$) was computed as the Pearson correlation between the full $119 \times 119$ pairwise cosine distance matrices at two timepoints, quantifying the degree to which inter-slide similarity relationships were preserved, ranging from 0 to 1.

For $D_{cos}$, values were averaged across all slides and all timepoint pairs sharing the same time interval. For $MR_{1NN}$ and $r_{Mantel}$, each of which generates a single value per timepoint pair, values were averaged across all pairs sharing the same interval. Analyses were conducted both across the full observation period and restricted to post-maintenance timepoints.

## Color Analysis of Scanner and Tissue

To assess scanner colour reproducibility, the Sierra slide (PathQA, UK) was imaged on the Stavanger scanner every 2 weeks (together with the tissue slides) and processed using PathQA’s standard methodology. Briefly, Red, Green and Blue (RGB) values were extracted for each of the 55 patches scanned that represent a wide range of real stain spectral responses across the histopathology gamut and compared to the true spectral values as measured using a spectrophotometer with calibration traceable to the National Physical Laboratory (NPL, U.K.). After conversion to CIELAB colour space, the mean CIEDE2000 colour change of the scanner compared to spectral truth at each timepoint and relative to the first scan over time was calculated using PathQA’s proprietary but fixed algorithm.

To assess natural change of stained tissue, very low dose scans on a Sierra-calibrated 1200dpi desktop scanner were collected at 2 week intervals of the Sierra slide and control prostate tissue slides (n=10) selected under the same parameters as the experimental prostate slides (n=119). After conversion of scans to CIELAB colour space, the mean CIEDE2000 colour change of the Sierra slide and control tissue slides from the first scan were calculated.

To assess impact of illumination on stain photochemical change, further tissue control slides (n=10) and a Sierra slide underwent high dose scans with more exposure than that of a WSI device on a scanning spectrophotometer rig at approximately monthly intervals. The spectral transmission measurements were converted to CIELAB colour space, and the mean CIEDE2000 colour change of the Sierra slide and tissue slides from the first measurement were calculated. At the end of the experimental period the tissue slides were subjected to an intense dosage of scanner illumination by scanning 100 times each in a short period of time.

## Computing hardware and software

**Programming environment and dependencies:** All AI model inference experiments were conducted using Python (v3.8.10) with PyTorch (v2.0.0, CUDA 12.2) as the deep learning framework. Pre-trained foundation model weights were obtained from their official HuggingFace repositories and integrated using ViT implementations from the timm library (v0.9.8).

**WSI pre-processing and data handling:** WSI access was facilitated through OpenSlide[52] (v4.0.0) and openslide-python (v1.3.1), while tissue segmentation models were implemented using PyTorch's segmentation_models_pytorch library (v0.3.3). Data format compatibility between TFRecord files and PyTorch[53] was achieved using DareBlopy (v0.0.5). Image augmentations were applied through Albumentations[54] (v1.3.1) and Stainlib[55] (v0.6.1), with basic image processing tasks handled by Pillow (v9.4.0) and OpenCV-python[56].

**Computing infrastructure:** Experiments were executed on 40 GB A100 NVIDIA GPUs on the high-performance cluster Alvis at C3SE (Chalmers Centre for Computational Science and Engineering), and Berzelius at the National Supercomputer Centre at Linköping University. Containerization was managed through Docker (v20.10.21) for local image preprocessing and Singularity/Apptainer for cluster-based model inference.

**Analysis and visualization:** Data management and statistical analyses utilized NumPy (v1.24.0), scikit-learn (v1.2.2), Pandas (v1.5.3) and SciPy (v1.16.2) in Python, while visualization was accomplished using Matplotlib (v3.7.1) and Seaborn (v0.12.2) in Python, with final figure assembly performed in Biorender.

# Data availability

The PACMAN dataset, comprising all longitudinal and baseline scans of the 119 biopsy slides, will be made publicly available upon publication. Currently, access for non-commercial research purposes subject to data sharing agreements and in compliance with applicable Norwegian legislation can be applied for by contacting Emiel Janssen, Stavanger University Hospital (emilius.adrianus.maria.janssen@sus.no). A subset of the data used for model development are available for non-commercial purposes subject to a CC BY-SA-NC 4.0 license as part of the PANDA challenge dataset: https://panda.grand-challenge.org/data/.

# Code availability

Core components of our end-to-end codebase and the FMs rely on open-source repositories. For the multiple instance learning, end-to-end training pipeline we have used https://github.com/AMLab-Amsterdam/AttentionDeepMIL and https://github.com/huggingface/pytorch-image-models, as well as the torch library (https://github.com/pytorch/pytorch) for model training and prediction. For the FMs, we have used the publicly available models from https://huggingface.co/MahmoodLab/UNI, https://huggingface.co/paige-ai/Virchow2 and https://huggingface.co/MahmoodLab/CONCH. To allow for independent replication all the steps for model training and design have been described in sufficient detail in the Methods sections. The end-to-end model code cannot be shared publicly due to ongoing efforts to commercialize the developed models as CE-IVDR certified medical software.

# Funding

A.B. received a grant from the Health Faculty at the University of Stavanger, Norway. M.E. received funding from the Swedish Research Council (2020-00692), Swedish Cancer Society (24 3692 Pj and 25 4908 S Tu), Swedish Prostate Cancer Society, Nordic Cancer Union, Karolinska Institutet (2022-01927 and 2021-00435), and Region Stockholm. K.K. received funding from the SciLifeLab & Wallenberg Data Driven Life Science Program (KAW 2024.0159), ELLIS Institute Finland (ELLIS PI 2025), Swedish Cancer Society (25 4893 Pj), Instrumentarium Science Foundation, Karolinska Institute Research Foundation, and Orion Research Foundation. R.S. received funding from Innovate UK (Future Leaders Fellowship MR/V023314/2).

# Acknowledgments

We want to thank Silja Kavlie Fykse and Desmond Mfua Abono for assisting with data collection in Stavanger and acknowledge the patients who participated in the NordCaP project and contributed the clinical information that made this study possible. Computational resources were provided by the National Academic Infrastructure for Supercomputing in Sweden (NAISS), funded by the Swedish Research Council, and by the Berzelius system funded by the Knut and Alice Wallenberg foundation and operated by NAISS.

# Author contributions

X.J. developed the analytical methodology and conducted the statistical analyses. A.B., E.G., and E.A.M.J. collected, assessed and curated clinical datasets. X.J., A.B., N.M., A.C. contributed to digitization, pre-processing and management of whole slide image data. R.S. and L.C. conducted spectrophotometric analyses. X.J., N.M., A.C., and K.K. developed AI models. X.J., A.B., N.M., R.S., L.C., M.E., E.A.M.J. and K.K. analyzed and interpreted the study results. X.J., N.M., A.C. and K.K. acquired, optimized and maintained computing platforms. A.B., M.E., R.S. and K.K. acquired funding. K.K. conceived of the study. K.K. takes responsibility for the integrity and accuracy of the analysis in this study. X.J. and A.B. drafted the manuscript. All authors reviewed, edited and approved the manuscript.

# Competing interests

N.M., A.C., and K.K. are shareholders of Clinsight AB. M.E. is a shareholder of Clinsight AB and A3P Biomedical AB, and holds patents in A3P Biomedical AB. R.S. is a shareholder of PathQA. The remaining authors declare no competing interests. The corresponding author had full access to all the data in the study and had final responsibility for the decision to submit for publication.

# Figures and tables

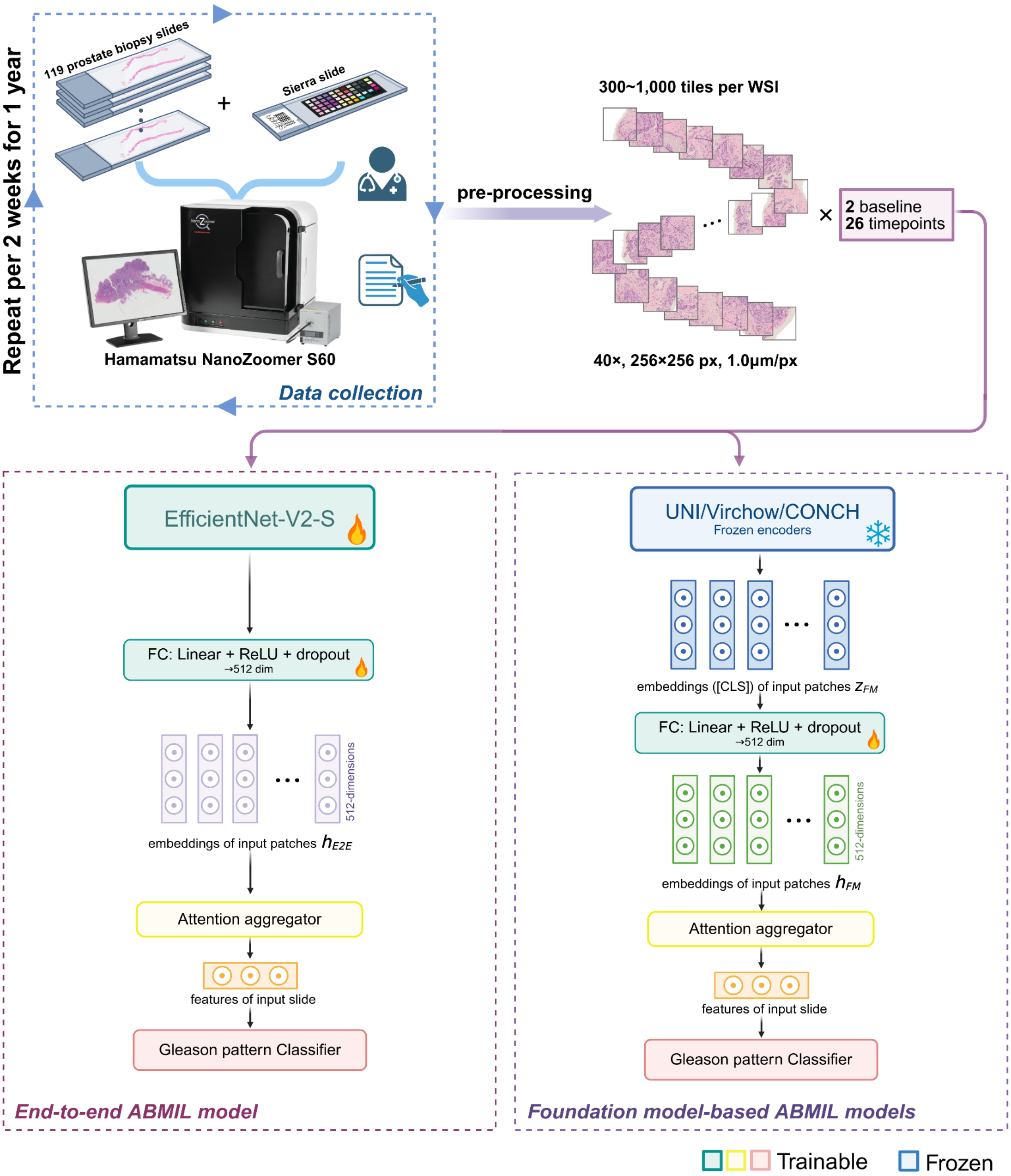

**Figure 1**. **Overview of the study design.** A set of 119 prostate cancer biopsy slides and a Sierra color calibration slide was scanned every two weeks for one year. The whole slide images were preprocessed by a segmentation model that detected regions with tissue and split them into image patches with 256×256 pixels. The tiles served as input to the frozen foundation model encoders for feature extraction and to the task-specific models for attention aggregation and Gleason pattern classification.

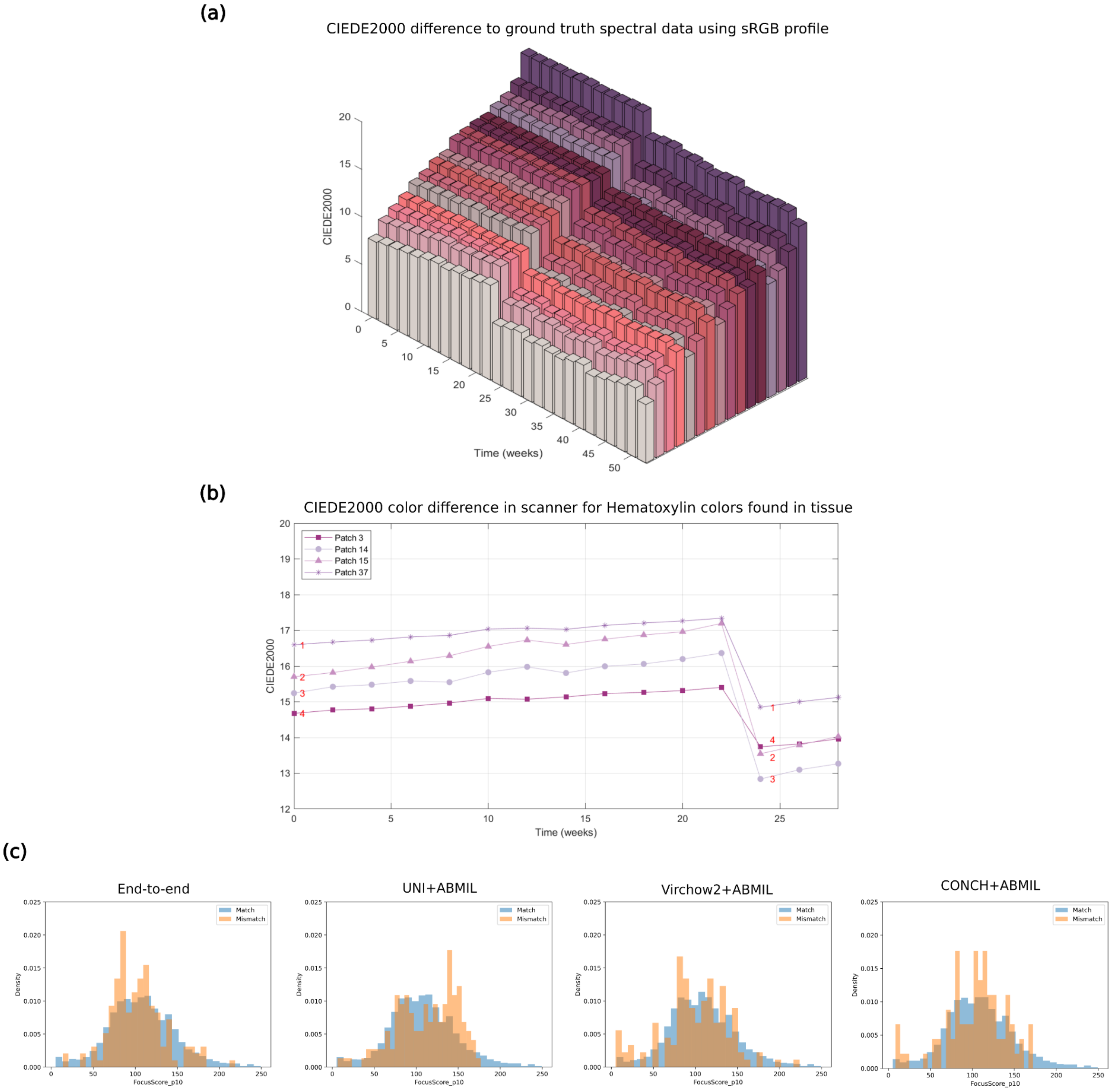

**Figure 2. Imaging quality assessment for scanner and WSIs at 26 timepoints**. **(a)** CIEDE2000 difference of the scanner’s general H&E performance to ground truth spectral data using standard RGB profile. **(b)** Inspection of hues relevant to prostate H&E (only 4/20 from Sierra shown for ease of visualisation) focused around the maintenance event. A color ‘fingerprint’ seems to change over time (with some hues changing by more than a CIEDE2000 of 2 , within human perception) and in the order of the magnitude of the errors (all change is greater than CIEDE2000 of 2and perceptible to humans) after the maintenance event, potentially uniquely to just this scanner **(c)** Distribution of the focus scores measured by $10^{th}$ percentile of the tile-level distribution for WSIs. The blue group is the ones matching the majority of the ISUP prediction, and the orange group is the ones differing.

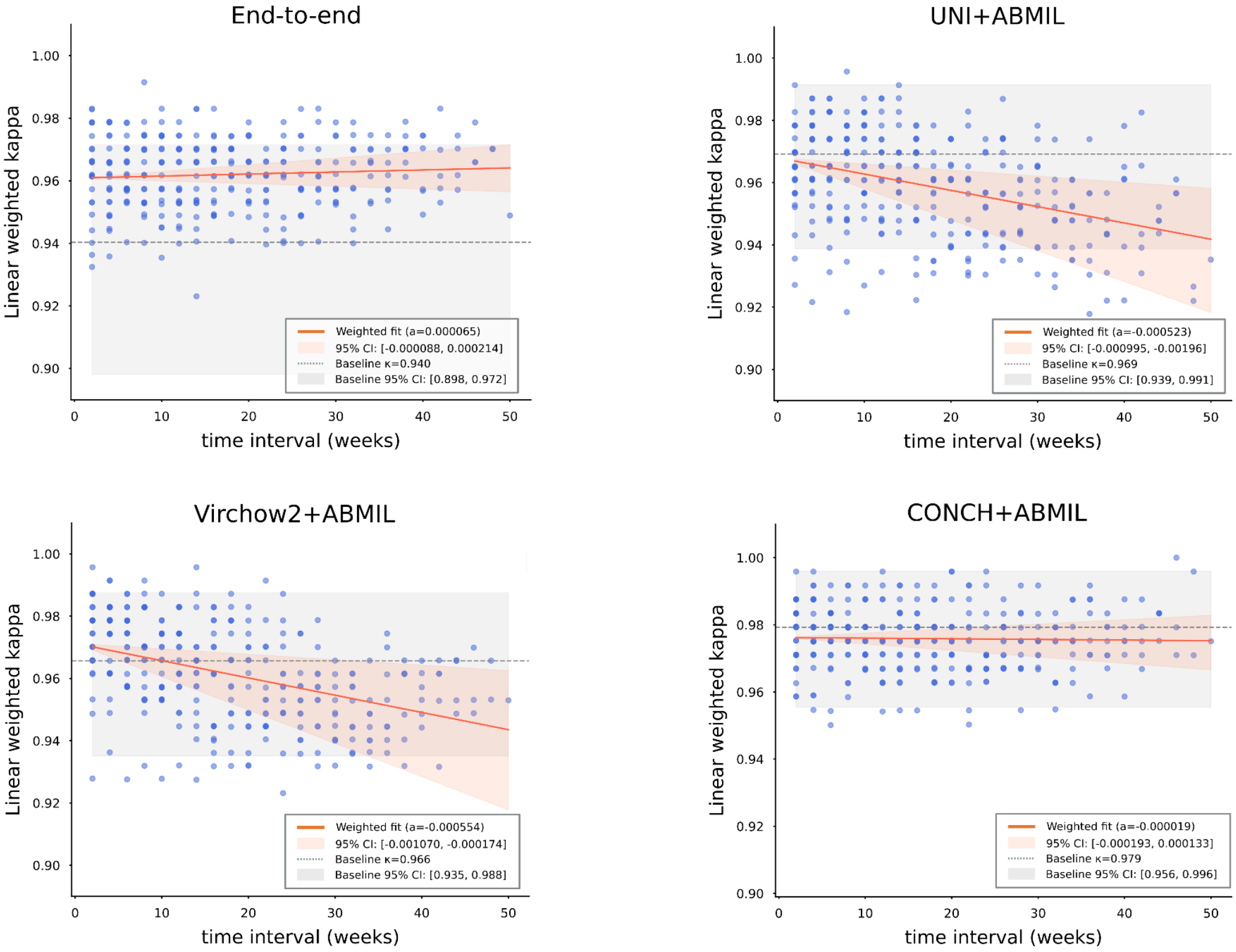

**Figure 3. Weighted linear fit kappa vs. time interval.** For each model, the same 119 slides were graded at every pair of timepoints, and the agreement between the two sets of ISUP predictions (linear weighted kappa, LWK) is plotted against the time interval separating the two scans; a downward trend indicates that predictions become less consistent the further apart in time the slides were scanned. The blue points represent the pairwise LWK of the ISUP predictions, the orange line with the shaded fan represents the weighted linear fit of the performance trend with the 95% confidence interval, and the gray dashed line with the shaded zone represents the model baseline agreement with the 95% confidence interval.

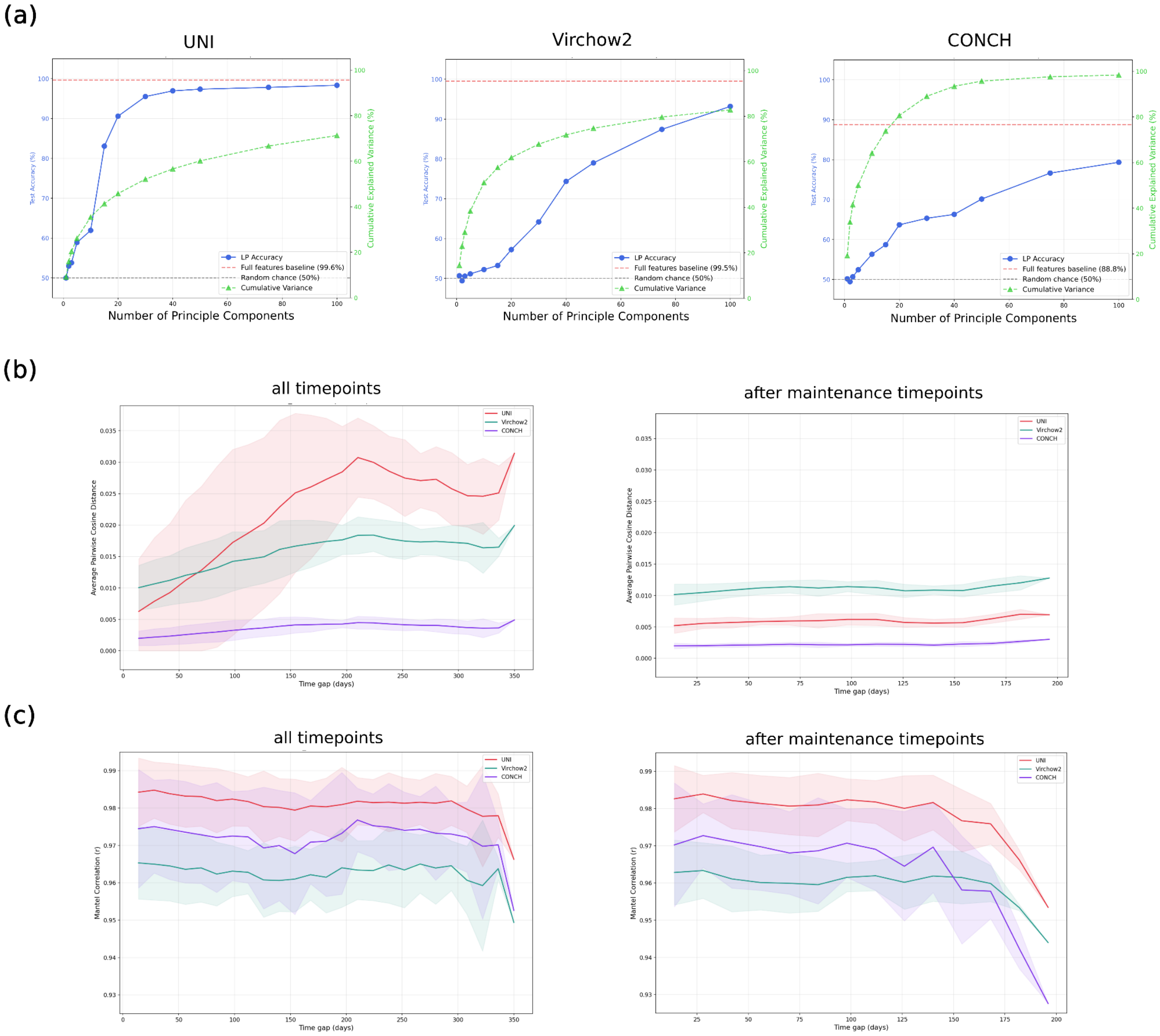

**Figure 4. Feature representation analysis.** **(a)** Binary classification accuracy with increasing number of principal components (1-100) using linear probing. The red dash line is the baseline (using the full dimensionality of the feature embeddings), and the green curve shows accumulation of the explained variance. **(b)** The average pairwise cosine distance ($D_{cos}$) for each pair of timepoints obtained by calculating the cosine distance between each slide's embedding at the two timepoints and averaging across all 119 slides, to quantify the absolute magnitude of embedding drift. Feature space stability over the full time span and after the maintenance event is measured by averaging across all timepoint pairs sharing the same time interval. **(c)** The Mantel correlation ($r_{Mantel}$), obtained as the Pearson correlation between the full 119 × 119 pairwise cosine distance matrices at two timepoints, quantifying the degree to which inter-slide similarity relationships were preserved. The shaded regions represent ± one standard deviation across the contributing timepoint pairs at each interval.

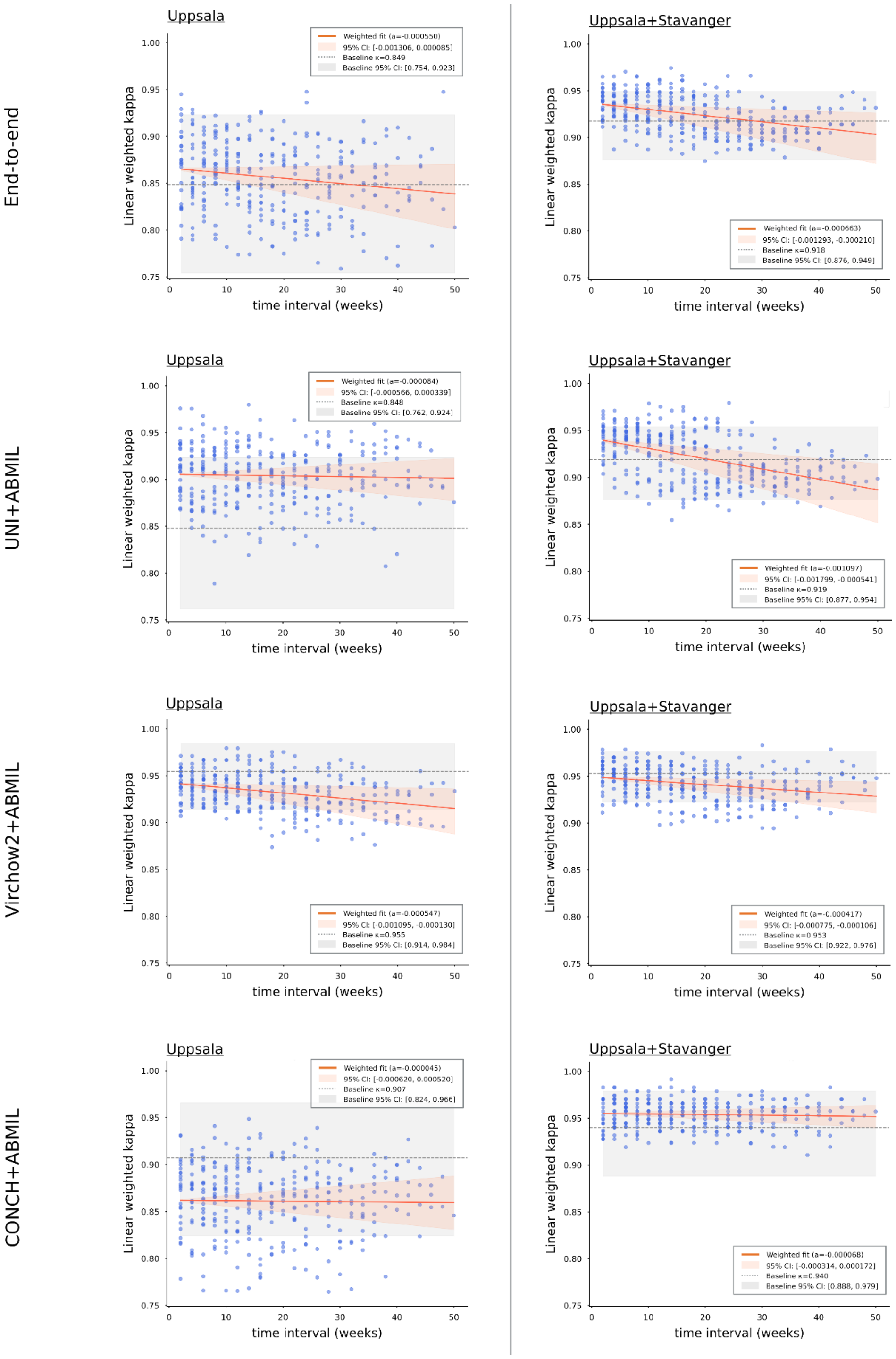

**Figure 5. Effect of including target-domain data during model training.** Similarly to Figure 3, prediction agreement over time for the end-to-end, UNI+ABMIL, Virchow2+ABMIL and CONCH+ABMIL models: pairwise LWK between ISUP predictions on the 119 slides versus the time interval between scans, with the weighted linear fit (95% CI) and baseline agreement (95% CI). Left column: models trained only on STHLM3 WSIs digitized in Uppsala (Aperio AT2). Right column: models trained on the same data, with approximately 30% of the Uppsala training tissue cores replaced by Stavanger WSIs digitized on the same NanoZoomer S60 scanner used for the longitudinal test set, prior to the start of the study (February 2022 – February 2023).

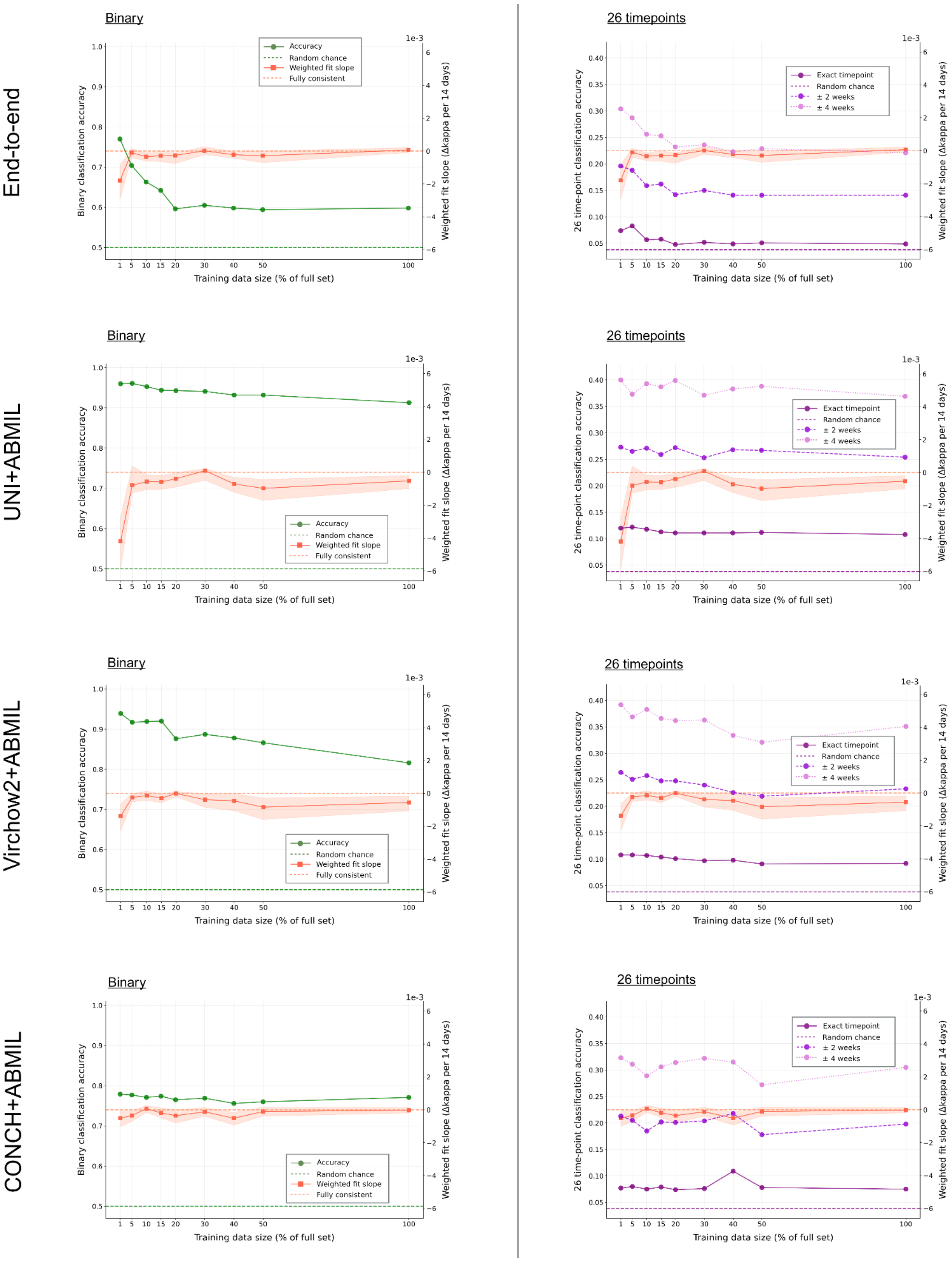

**Figure 6. Effect of training data size on temporal encoding and prediction stability.** The end-to-end, UNI+ABMIL, Virchow2+ABMIL and CONCH+ABMIL models were trained on random subsets of 1% to 100% of the main training data, stratified by ISUP grade. Temporal encoding in the task-specific tile embeddings was assessed by linear probing: a linear classifier was trained on the tile embeddings to predict whether a scan was acquired before or after the scanner maintenance (binary) or its exact timepoint among the 26 scanning sessions, with higher accuracy indicating more time-related information retained in the embeddings. Prediction stability is shown as the slope of the weighted linear fit of pairwise prediction agreement (LWK) versus time interval, as in Figure 3 (negative values indicate declining consistency over time), together with the baseline agreement between back-to-back scans.

| **Model** | **Classification accuracy** | | | |
| --- | --- | --- | --- | --- |
| | **Binary<br>(pre-/post-maintenance)** | **26 timepoints** | | |
| | | **exact** | **± 2 weeks** | **±4 weeks** |
| **Foundation model encoders ($z_{FM}$)** | | | | |
| UNI | 0.997 | 0.203 | 0.418 | 0.567 |
| Virchow2 | 0.995 | 0.188 | 0.368 | 0.509 |
| CONCH | **0.888** | **0.104** | **0.261** | **0.383** |
| **Task-specific ABMIL tile embeddings** | | | | |
| UNI+ABMIL ($h_{FM}$) | 0.913 | 0.108 | 0.254 | 0.369 |
| Virchow2+ABMIL ($h_{FM}$) | 0.861 | 0.092 | 0.233 | 0.351 |
| CONCH+ABMIL ($h_{FM}$) | 0.771 | 0.075 | 0.198 | 0.305 |
| End-to-end ($h_{E2E}$) | **0.598** | **0.049** | **0.141** | **0.221** |

**Table 1. Linear probing of temporal information in tile representations.** Linear classifiers were trained on tile-level representations to predict the acquisition time of each scan, either as a binary task (scanned before or after the scanner maintenance event) or as a 26-class task (exact scanning timepoint). For the 26-class task, accuracy is also reported with tolerance windows of ±2 weeks (±1 timepoint) and ±4 weeks (±2 timepoints). Representations were taken from the frozen foundation model encoders ($z_{FM}$) and from the tile embeddings of the task-specific models ($h_{FM}$, $h_{E2E}$). Higher accuracy indicates more time-related information in the representations, chance level is 0.5 for the binary task and 0.038 for the 26-class task.

# Appendix

# Temporal stability limits of AI-based pathology: A longitudinal stress test of Gleason grading Models

Xiaoyi Ji[1]†, Anders Blilie[2,3]†, Nita Mulliqi[1], Richard Salmon[4], Louise Colllins[4], Einar Gudlaugsson[2], Andrea Camilloni[1], Martin Eklund[1], Emilius A.M. Janssen[2,5,6], Kimmo Kartasalo[7,8,1,9]

1. Department of Medical Epidemiology and Biostatistics, Karolinska Institutet, Stockholm, Sweden
2. Department of Pathology, Stavanger University Hospital, Stavanger, Norway
3. Faculty of Health Sciences, University of Stavanger, Stavanger, Norway
4. PathQA Ltd, United Kingdom
5. Department of Chemistry, Bioscience and Environmental Engineering, University of Stavanger, Stavanger, Norway
6. Institute for Biomedicine and Glycomics, Griffith University, Queensland, Australia
7. ELLIS Institute Finland, Espoo, Finland
8. Department of Computing, Faculty of Technology, University of Turku, Turku, Finland
9. Science for Life Laboratory (SciLifeLab), Karolinska Institutet, Stockholm, Sweden

† These authors contributed equally.

Correspondence to: Kimmo Kartasalo, kimmo.kartasalo@ki.se

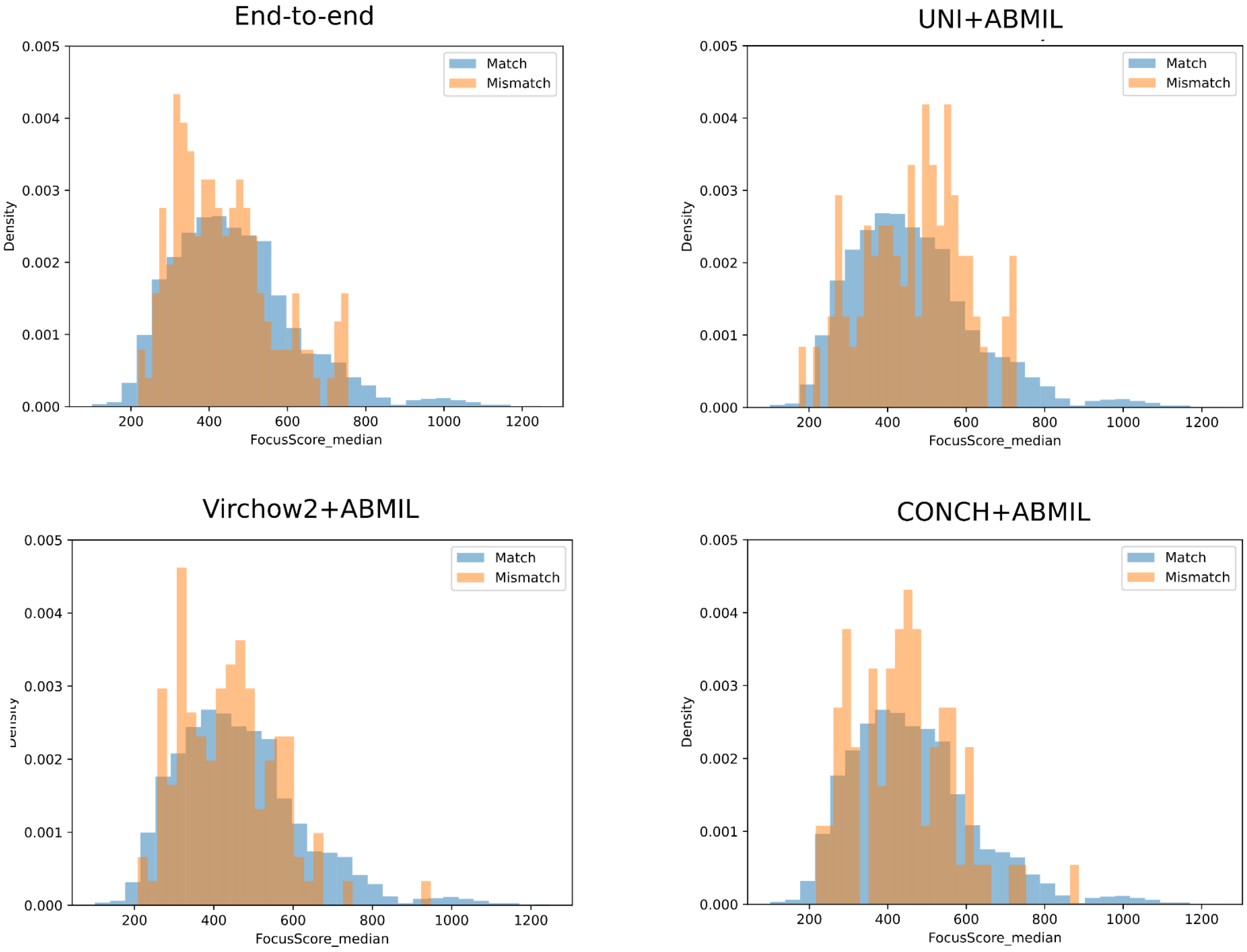

**Extended Figure 1**. Distribution of the focus scores measured by median of the tile-level distribution for WSIs. The blue group is the ones matching the majority of the ISUP prediction, and the orange group is the ones differing. No obvious differences were observed in the two groups.

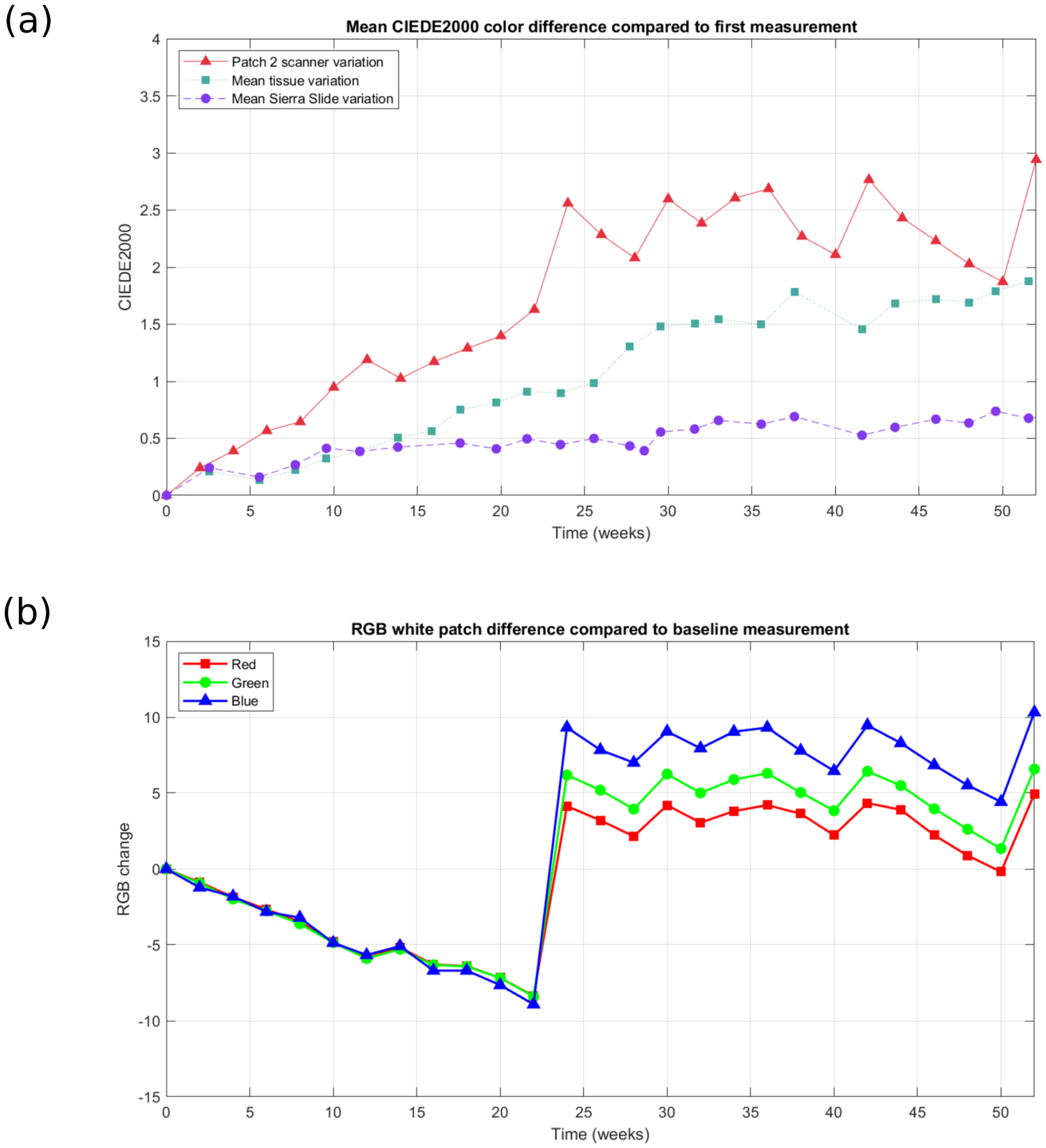

**Extended Figure 2.** **(a)** Scanner, tissue and calibration slide color variation compared to the first measurement across the experiment time period as perceptual changes using the CIEDE2000 metric. **(b)** The relative RGB response of scanner hardware broadly reveals 3 phases of optical characteristics over less than one year.

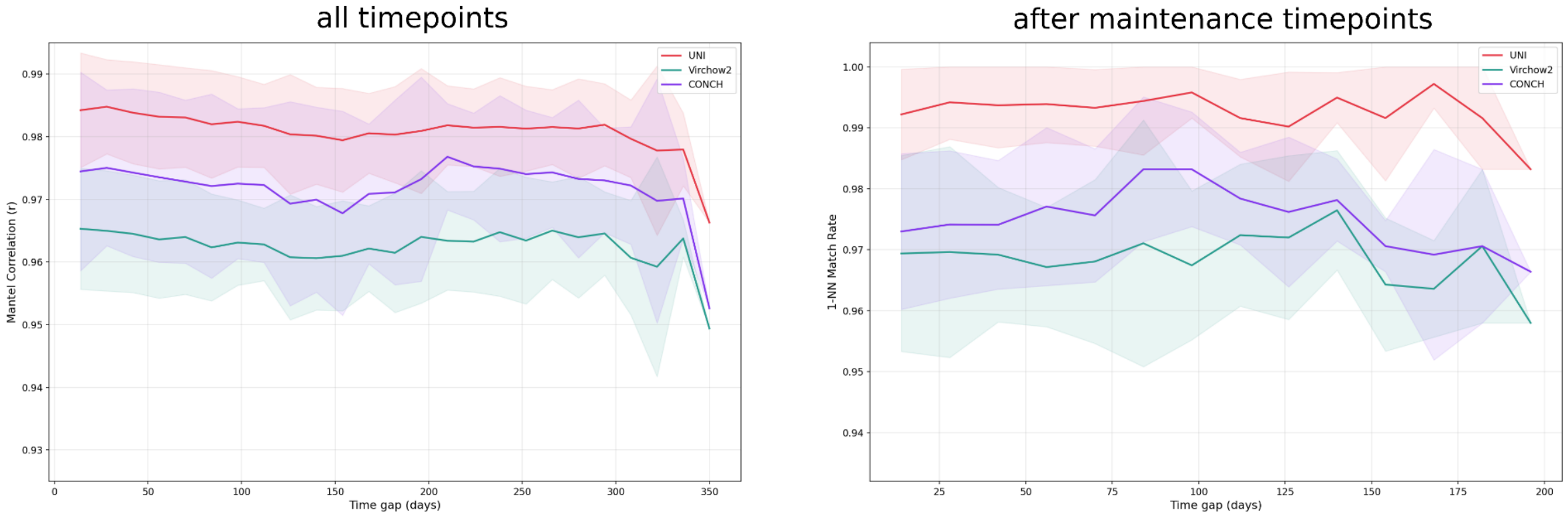

**Extended Figure 3**. The 1-nearest neighbor match rate ($MR_{1NN}$) versus interval between pairwise timepoints, for all timepoints (including maintenance event) and timepoints after maintenance, to assess local slide identity preservation. The values were averaged across all pairs sharing the same interval.

| | **UNI** | **Virchow2** | **CONCH** |
| --- | --- | --- | --- |
| **Type** | Vision | Vision | Vision-language |
| **Architecture** | ViT-L/16 | ViT-H/14 | ViT-B/16 |
| **Objective** | DINOv2 | Modified DINOv2 | CoCa |
| **pretraining WSI no.** | 100K | 3.1M | 1.17M<br>image-caption pairs |
| **pretraining tile no.** | 100M | 1700M | |
| **Parameter no.** | 303M | 631M | 90M |
| **Feature dimension** | 1,024 | 2,560 | 512 |

**Extended Table 1.** Configurations of the pretrained foundation model encoders used as feature extractors. K stands for $10^3$ and M for $10^6$.

| Training data percentage | Classification accuracy | | | |
|---|---|---|---|---|
| | **Binary (pre-/post-maintenance)** | **26 timepoints** | | |
| | | **exact** | **± 2 weeks** | **±4 weeks** |
| **End-to-end ABMIL tile embeddings ($h_{E2E}$)** | | | | |
| 100% | 0.598 | 0.049 | 0.141 | 0.221 |
| 50% | 0.594 | 0.051 | 0.141 | 0.229 |
| 40% | 0.598 | 0.049 | 0.141 | 0.223 |
| 30% | 0.605 | 0.052 | 0.150 | 0.236 |
| 20% | 0.596 | 0.048 | 0.142 | 0.232 |
| 15% | 0.642 | 0.058 | 0.162 | 0.253 |
| 10% | 0.663 | 0.057 | 0.159 | 0.256 |
| 5% | 0.704 | 0.083 | 0.188 | 0.287 |
| 1% | 0.770 | 0.074 | 0.196 | 0.304 |
| **Task-specific UNI+ABMIL tile embeddings ($h_{FM}$)** | | | | |
| 100% | 0.913 | 0.108 | 0.254 | 0.369 |
| 50% | 0.932 | 0.112 | 0.267 | 0.388 |
| 40% | 0.932 | 0.111 | 0.268 | 0.383 |
| 30% | 0.941 | 0.111 | 0.253 | 0.371 |
| 20% | 0.943 | 0.111 | 0.272 | 0.399 |
| 15% | 0.944 | 0.113 | 0.259 | 0.387 |
| 10% | 0.953 | 0.118 | 0.271 | 0.393 |
| 5% | 0.961 | 0.122 | 0.265 | 0.373 |
| 1% | 0.960 | 0.120 | 0.273 | 0.400 |
| **Task-specific Virchow2+ABMIL tile embeddings ($h_{FM}$)** | | | | |
| 100% | 0.861 | 0.092 | 0.233 | 0.351 |
| 50% | 0.866 | 0.091 | 0.219 | 0.321 |
| 40% | 0.878 | 0.098 | 0.226 | 0.334 |
| 30% | 0.887 | 0.097 | 0.240 | 0.363 |
| 20% | 0.876 | 0.101 | 0.248 | 0.362 |
| 15% | 0.920 | 0.104 | 0.248 | 0.366 |
| 10% | 0.919 | 0.107 | 0.258 | 0.383 |
| 5% | 0.917 | 0.108 | 0.251 | 0.369 |
| 1% | 0.939 | 0.108 | 0.264 | 0.392 |
| **Task-specific CONCH+ABMIL tile embeddings ($h_{FM}$)** | | | | |
| 100% | 0.771 | 0.075 | 0.198 | 0.305 |
| 50% | 0.760 | 0.078 | 0.178 | 0.272 |
| 40% | 0.756 | 0.109 | 0.218 | 0.315 |
| 30% | 0.769 | 0.076 | 0.204 | 0.322 |
| 20% | 0.765 | 0.074 | 0.201 | 0.314 |
| 15% | 0.774 | 0.079 | 0.202 | 0.306 |
| 10% | 0.771 | 0.075 | 0.185 | 0.289 |
| 5% | 0.777 | 0.080 | 0.205 | 0.311 |
| 1% | 0.779 | 0.077 | 0.213 | 0.323 |

**Extended Table 2.** Linear probing classification accuracy values using tile embeddings for attention aggregation, extracted from the three task-specific models with decreasing amount of training data. Random chance is 0.5 for binary classification, and 0.038 for the 26-timepoint classification task.